\documentclass[10pt,a4paper,twocolumn]{article}

\usepackage[T1]{fontenc}
\usepackage[utf8]{inputenc}
\usepackage[british]{babel}
\usepackage{amsmath}
\usepackage{newtxtext,newtxmath}      
\usepackage{bm}
\usepackage[final]{microtype}
\usepackage[a4paper,top=20mm,bottom=22mm,left=17mm,right=17mm,columnsep=6mm]{geometry}

\usepackage{graphicx}
\graphicspath{{figures/}}
\usepackage{booktabs,tabularx,array}
\usepackage[font=small,labelfont=bf,labelsep=period,justification=justified]{caption}

\usepackage{titlesec}
\usepackage{enumitem}

\usepackage[noadjust]{cite}           

\usepackage{xurl}
\usepackage[hidelinks]{hyperref}
\providecommand{\doi}[1]{\href{https://doi.org/#1}{\nolinkurl{#1}}}

\hypersetup{
  pdftitle={Physically Constrained Operational-State Conditioned Reliability Modelling of Borehole Pumps in Decentralised Water Systems},
  pdfauthor={Blessed Ziyambe, Nnamdi I. Nwulu, Seun O. Olukanmi},
  pdfkeywords={covariate model; decentralised water systems; groundwater; pump reliability; proportional hazards; best-efficiency point; identifiability}
}

\titleformat{\section}{\normalfont\large\bfseries}{\thesection.}{0.5em}{}
\titleformat{\subsection}{\normalfont\normalsize\bfseries}{\thesubsection}{0.5em}{}
\titlespacing*{\section}{0pt}{1.4ex plus .6ex minus .2ex}{0.7ex plus .2ex}
\titlespacing*{\subsection}{0pt}{1.1ex plus .5ex minus .2ex}{0.5ex plus .2ex}

\newcommand{\TDS}{\mathrm{TDS}}
\newcommand{\vz}{\mathbf{z}}
\newcommand{\vbeta}{\bm{\beta}}
\newcommand{\vtheta}{\bm{\theta}}
\newcommand{\T}{^{\top}}
\newcommand{\dd}{\,\mathrm{d}}
\newcolumntype{L}{>{\raggedright\arraybackslash}X}
\newcolumntype{Y}[1]{>{\hsize=#1\hsize\linewidth=\hsize\raggedright\arraybackslash}X}
\newcolumntype{C}[1]{>{\centering\arraybackslash}p{#1}}

\makeatletter
\newcommand{\bstctlcite}[1]{\@bsphack\if@filesw
  \immediate\write\@auxout{\string\citation{#1}}\fi\@esphack}
\makeatother

\begin{document}
\bstctlcite{BSTcontrol}

\twocolumn[{%
\begin{center}
{\LARGE\bfseries Physically Constrained Operational-State Conditioned Reliability Modelling of Borehole Pumps in Decentralised Water Systems\par}
\vspace{1.1em}
{\large Blessed Ziyambe\textsuperscript{1,*}, Nnamdi I. Nwulu\textsuperscript{1}, Seun O. Olukanmi\textsuperscript{1,2}\par}
\vspace{0.8em}
{\small
\textsuperscript{1}\,Center for Cyber-Physical Food, Energy and Water Systems (CCP-FEWS), University of Johannesburg, P.O. Box 524, Auckland Park, Johannesburg 2006, South Africa\par
\vspace{0.2em}
\textsuperscript{2}\,School of Computer Science and Applied Mathematics, University of the Witwatersrand, Johannesburg, Gauteng, South Africa\par
\vspace{0.5em}
ORCID: Blessed Ziyambe \url{https://orcid.org/0000-0002-7639-6756}; Nnamdi I. Nwulu \url{https://orcid.org/0000-0003-2607-7439};\\ Seun O. Olukanmi \url{https://orcid.org/0000-0003-0883-5988}\par
\vspace{0.3em}
Corresponding author\textsuperscript{*}: Blessed Ziyambe (email: \href{mailto:bziyambe@ieee.org}{bziyambe@ieee.org})\par}
\end{center}
\vspace{1.2em}
}]

\begin{abstract}
\noindent Reliability assessments of small pumps in decentralised water systems still rest on a constant, memoryless failure rate, even though such pumps seldom run at a fixed head, flow or water quality. An earlier formulation scaled this rate by a power law of head, flow and total dissolved solids (TDS). We show that the formulation is an exponential proportional-hazards model with log-transformed covariates, and hence a special case of the Cox, Weibull proportional-hazards and inverse-power-law accelerated-life models. The claim is narrowed to a covariate specification for a small borehole pump, in which head and flow originate from the pump and system curves. The flow enters through a two-sided term about the best-efficiency point, and the exponents are bounded by bearing-life and erosive-wear relations. The only real data available, 41,715 groundwater-level measurements and 116 pumping-test, records from the National Groundwater Archive for the Cape Winelands, South Africa, contain no failure records and hence these records were utilised in generating physically admissible operating states, and not to calibrate the model. Information-matrix, profile-likelihood and Monte-Carlo analyses show that, with the quantities these data can describe, the TDS exponent cannot be identified and the head and flow exponents are confounded (estimator correlation 0.83); some 1,147 failures of monitored pumps would be needed to estimate the head exponent with a standard error of 0.25. In simulation research with known truth, the proposed model predicted held-out failures best only when its own assumptions are held. The contribution of this work is a testable model structure, its data needs and an open calibration pipeline, not a validated predictive model.
\end{abstract}

\noindent \textbf{Keywords:} covariate model; decentralised water systems; groundwater; pump reliability; proportional hazards; best-efficiency point; identifiability

\section{Introduction}
\label{sec:1}

As an alternative to centralised supply: modular, adaptive and decentralised water systems are gaining traction~\cite{stoler2022,wutich2023,hasnat2025}. Their service continuity rests heavily on local management, community involvement and funding~\cite{ahmed2026}. When households take on the role of the operator, they often maintain irregular maintenance responsibilities~\cite{cropper2025}. Similar considerations apply to temporary settlements such as remote work camps, which are the key focus of this current research. In schemes that rely on a borehole pump to draw groundwater, the failure of the pump regularly affects the water supply, making its reliability critical.

Calculations on reliability for such pumps mainly focus on the exponential model, which assumes that the failure rate is fixed and independent of both operating conditions and age. The limits of this assumption are discussed in the review articles on hazard-rate modelling by~\cite{chiodo2021} and in the theory of reliability for water networks by~\cite{zarghami2021}. Field operation strains this assumption in two ways. Other authors discovered that a pump's point of operation is determined by the intersection of the system and the pump curves, which affects the water level, as well as the drive speed in a solar installation~\cite{gulich2020}. Furthermore, in several systems, intermittent supply is a frequent operation mode rather than an occasional fault~\cite{taylor2019}, and limitations on energy are driven straightforwardly into water-system performance~\cite{zuloaga2019,zuloaga2022}. The selection of the energy supply is a design variable for the community supply~\cite{tabiri2026}.

Integrating operating conditions into a failure-rate model is not a new concept. Several authors worked on different aspects of this concept for instance~\cite{cox1972,kumar1994} worked on proportional-hazards models, while~\cite{nelson2009,bagdonavicius2001} worked on accelerated-life with inverse-power-law stress relations. Moreover, authors~\cite{milhdbk217f1995,jadhav2023} conducted research on multiplicative stress factors of reliability, which culminated in a handbook. All models scale at a baseline rate according to a specific function of the covariates. For numerous decades the Weibull proportional-hazards models that include condition-monitoring covariates have been applied to engines and pumps~\cite{jardine1987,vlok2002,jardine2006}, and regression extensions of exponential-type lifetime distributions continue to be relevant~\cite{zeghdoudi2026}. The open practical questions for decentralised water systems are which covariates are physically admissible for a small borehole pump, whether their impact can be pinpointed using the actual utilities data, and the number of failure records adequate for a credible calibration needs.

The current work focuses on the multiplicative power law of head, flow and total dissolved solids (TDS) as the exponential failure rate conditioning factor. The present work re-examines that proposal against the standard covariate models, against pump physics and against the only real data available to the authors. It makes four contributions:

\begin{enumerate}[leftmargin=*,itemsep=2pt,topsep=4pt]
\item It shows that the power-law conditioning factor is an exponential proportional hazards (PH) model with log-transformed covariates, and positions it against the Cox, Weibull-PH and accelerated failure-time (AFT) models fitted to the same operating data.
\item It constraints head and flow through the pump and system curves, substitutes the uniform flow term with a bidirectional term surrounding the best-efficiency point (BEP), and restricts the exponents according to bearing-life and erosive-wear correlations.
\item By using the 41,715 measured groundwater levels from the Cape Winelands region of the Western Cape, South Africa, it gives the quantity of the exponents which can be identified and the number of failure records which would be adequate to estimate them.
\item It provides an open calibration and held-out testing pipeline that can be applied, unchanged, to field failure records once these become available.
\end{enumerate}

There is no claim to a validated predictive model. There were no pump failure records, and each failure time used in the comparisons below is simulated and labelled accordingly. The research is organized as follows. Section~\ref{sec:2} provides a summary of reliability methods for water infrastructure; Section~\ref{sec:3} sets out the exponential and covariate models; Section~\ref{sec:4} develops the pump-specific formulation; Section~\ref{sec:5} provides a description of the data and methods; Section~\ref{sec:6} reports the results, and Section~\ref{sec:7} and Section~\ref{sec:8} present a discussion and conclusions.

\section{Reliability techniques for water infrastructure}
\label{sec:2}

The study on reliability of water infrastructure has focused more on large networks~\cite{zarghami2021,sirsant2023}. Table~\ref{tab:1} provides a summary of the main types of methods encountered in the literature, along with the assumptions associated with each method and the data requirements for a small decentralised pump. The table is limited to the sources discussed in this research and does not make any claim to be the result of a systematic review.

\begin{table*}[t]
\centering
\caption{Reliability technique families pertinent to small decentralised water systems}
\label{tab:1}
\small
\begin{tabularx}{\textwidth}{@{}Y{1.05}Y{1.1}Y{1.05}Y{1.05}Y{0.75}@{}}
\toprule
\textbf{Method family} & \textbf{Key assumption} & \textbf{Data needed} & \textbf{What is absent for small pumps} & \textbf{Examples} \\
\midrule
Exponential & Constant, memoryless failure rate & Failure count and exposure & Ageing and operating state & ~\cite{chiodo2021,zarghami2021} \\
\addlinespace[2pt]
Weibull (no covariates) & Rate depends on age only & Failure and censoring times & Operating state & ~\cite{goyal2020,ayala2021,budimir2025,poudel2026} \\
\addlinespace[2pt]
Markov / semi-Markov & Discrete condition states, fixed transition laws & State histories, transition times & Continuous operating variables & ~\cite{farahani2023,babayev2025,guo2025,vashishtha2025,rani2026} \\
\addlinespace[2pt]
Hydraulic (EPS, pressure-driven) & Network physics, calibrated demands & Network model and calibration data & Component failure process & ~\cite{torii2012,paez2020,choi2021,nair2022,wang2022,preeti2023,sidiropoulos2025} \\
\addlinespace[2pt]
Topological / surrogate & Connectivity stands in for hydraulics & Network graph & Physics and component failure & ~\cite{cassottana2020,sirsant2020,yu2024} \\
\addlinespace[2pt]
Operational, human-factor, energy nexus & Failures driven by operation, people, energy & Operator, energy and event data & Usually no component failure model & ~\cite{boryczko2022,zywiec2024,gu2025} \\
\addlinespace[2pt]
Covariate failure-rate models (PH, AFT, handbook factors) & Baseline rate scaled by covariates & Failure times with covariate histories & Requires failure records with covariates & ~\cite{cox1972,kumar1994,nelson2009,jardine2006,foster2018} \\
\addlinespace[2pt]
Resilience / hybrid systems & System-level recovery, configuration & Scenario or event data & Component failure statistics & ~\cite{momeni2022,alemagar2024} \\
\bottomrule
\end{tabularx}
\end{table*}

There are three observations from Table~\ref{tab:1} that bear directly on this current work. Firstly, the models that track operating or condition states, of significance semi-Markov and condition-based maintenance models, can enhance maintenance decisions relative to fixed-rate assumptions~\cite{jardine2006,guo2025}; however, they depend on detailed failure or condition histories~\cite{poudel2026}, that are rarely maintained by small operators. Second, covariate failure-rate models are well established for rotating machinery~\cite{jardine1987,vlok2002} and have already been carried into rural water supply:~\cite{foster2018} applied Cox and AFT models to some thirty years of hand pump records on the south coast of Kenya and associated failure risk with covariates such as groundwater salinity, depth and geology. Among the studies in Table~\ref{tab:1}, however, few include operating covariates in the failure process of small motorised pumps; pipe-failure do include covariates, but their focus is on buried pipes, not pumps~\cite{taiwo2025,noori2026}. Thirdly, studies at the system scale demonstrate that changes in supply configuration affect supply reliability. For instance,~\cite{momeni2022}, made an assessment on-site greywater reuse; that results concerns the supply configuration and should not be read as evidence of component-scale failure rates.

Monitoring and prediction in connection with reliability models can be added on by Digital-twin and edge-computing architectures~\cite{hallaji2021,alenezi2026}. They nevertheless depend on a failure model of the monitored component, which returns us to the question at the heart of this paper: how operating covariates ought to enter that model, and whether their effects can be estimated at all.

\section{Exponential and covariate failure-rate models}
\label{sec:3}

\subsection{Exponential model}
\label{sec:3.1}

If the time to failure $T$ of a pump is exponentially distributed with rate $\lambda$, then
\begin{equation}
R(t) = \Pr(T > t) = e^{-\lambda t}, \qquad h(t) = \lambda,
\label{eq:1}
\end{equation}

\noindent Where: $R(t)$ is the reliability (survival) function i.e. the probability that the pump continues operating at time $t$ measured in hours (h); $\Pr(\,)$ is probability; $h(t)$ is the hazard (instantaneous failure) rate (h\textsuperscript{$-1$}); and $\lambda$ is the constant failure rate (h\textsuperscript{$-1$}); and the mean time to failure is $\frac{1}{\lambda}$.

and the memoryless property holds:
\begin{equation}
\Pr(T > s + t \mid T > s) = \Pr(T > t).
\label{eq:2}
\end{equation}

\noindent Where $s \geq 0$ is the operating time (h) that the pump has already survived and $t$ is the additional time interval considered.

The model requires a single parameter, which is precisely its practical appeal when failure histories are short~\cite{meeker2022}.

\subsection{Covariate models}
\label{sec:3.2}

Let $\vz(t)$ indicate a vector of covariates. The Cox PH model~\cite{cox1972} gives the hazard as following
\begin{equation}
h(t \mid \vz) = h_{0}(t)\exp\{\vbeta\T\vz(t)\},
\label{eq:3}
\end{equation}

\noindent where: $h(t \mid \vz)$ is the hazard rate of a pump with covariate vector $\vz(t)$, $h_{0}(t)$ is the baseline hazard (the hazard when all covariates are zero), $\vbeta$ is the vector of regression coefficients (log-hazard ratios) and $\top$ is the transpose. The Cox model leaves the baseline $h_{0}$ unspecified. Fixing $h_{0}(t) = \lambda_{0}$ gives the exponential PH model, and fixing $h_{0}(t) = (k/\eta)(t/\eta)^{k - 1}$ the Weibull PH model, where $\lambda_{0}$ is a constant baseline failure rate (h\textsuperscript{$-1$}), $k > 0$ is the Weibull shape parameter and $\eta > 0$ is the Weibull scale parameter (h). The accelerated-life, or cumulative-exposure, model~\cite{bagdonavicius2001,nelson1980} instead rescales time,
\begin{equation}
\varepsilon(t) = \int_{0}^{t} e^{\vbeta\T\vz(u)}\dd u, \qquad R(t) = R_{0}\{\varepsilon(t)\}.
\label{eq:4}
\end{equation}

\noindent Where $\varepsilon(t)$ is the cumulative exposure (effective age) accumulated up to time $t$; $u$ is a dummy integration variable (time), and $R_{0}(\,)$ is the baseline reliability function evaluated at the effective age. The bold vector $\vbeta$ in equations \eqref{eq:3}--\eqref{eq:4} and Table~\ref{tab:2} denotes regression coefficients and differs from the scalar flow exponent $\beta$ introduced in Eq.~\eqref{eq:6}

For an exponential $R_{0}$ the two forms coincide~\cite{kalbfleisch2002}, and with a single applied stress $S$ and $z = \ln S$, Eq.~\eqref{eq:3} reduces to the inverse-power-law life--stress relation~\cite{nelson2009}.

\subsection{Survival under a time-varying operating state}
\label{sec:3.3}

For any hazard of the form $\lambda_{0}\Psi(t)$,
\begin{equation}
R(t) = \exp\left\{ -\lambda_{0}\int_{0}^{t}\Psi(u)\dd u \right\}
\label{eq:5}
\end{equation}

\noindent Where $\lambda_{0}$ is the baseline (reference state) failure rate (h\textsuperscript{$-1$}), $\Psi(t) \geq 0$ is the dimensionless operating-state multiplier at time $t$ (equal to 1 at the reference state, specified for borehole pumps in Eq.~\eqref{eq:6}), and $u$ is a dummy integration variable.

\begin{figure*}[t]
\centering
\includegraphics[width=\textwidth]{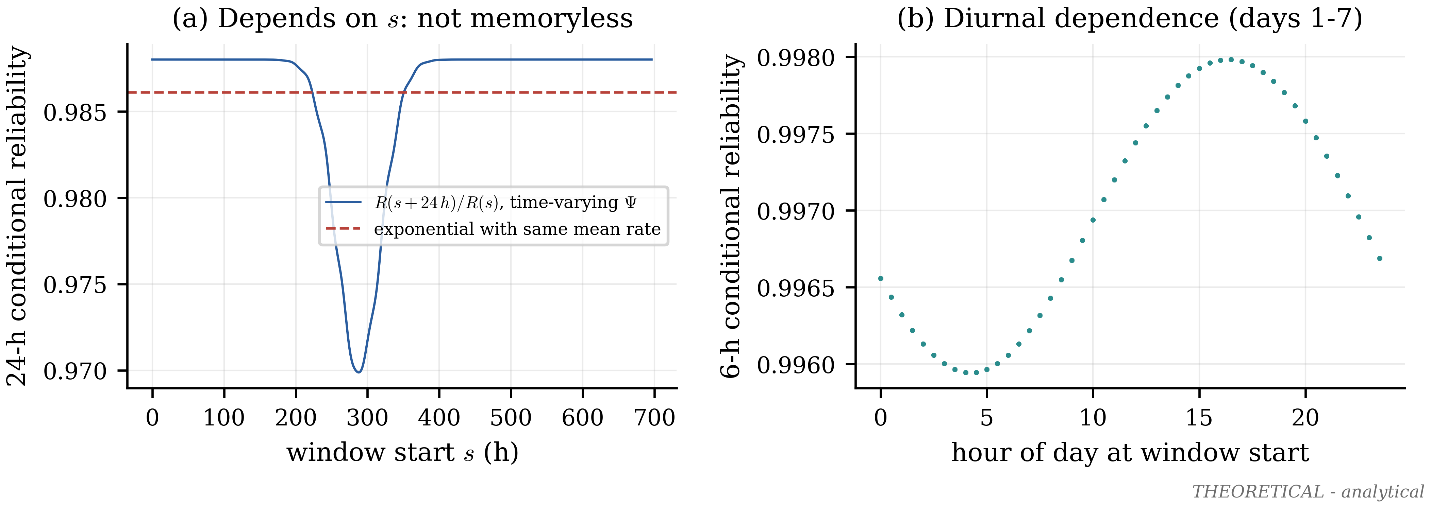}
\caption{Conditional reliability across fixed windows relies on the start time once $\Psi$ varies with time, so the memoryless property no longer holds (diurnal profile with a TDS transient; illustrative parameters in Section~\ref{sec:5.1}).}
\label{fig:1}
\end{figure*}

Equation~\eqref{eq:5} is simply the general survival function of a non-homogeneous hazard, and it is the cumulative-exposure form familiar from step-stress testing~\cite{nelson1980}. It reduces to the exponential model only when $\Psi$ constant; or else Eq.~\eqref{eq:2} no longer holds. Fig.~\ref{fig:1} illustrates the point for the diurnal operating profile of the current work: the probability of surviving the next 24 h fluctuates between 0.970 and 0.988 according to when the window opens, whereas an exponential model with the same mean rate gives 0.986 for every window.

A second, and less comfortable, result of Eq.~\eqref{eq:5} is that $\int_{0}^{t}\lambda_{0}\Psi(u)\dd u = \lambda_{0}\bar{\Psi}t$, where $\bar{\Psi}$ is the time average of $\Psi$. Over a fixed horizon the conditioned reliability is therefore indistinguishable from that of a classical exponential model with the re-rated constant $\bar{\Psi}\lambda_{0}$, and a rate of failure estimated under field conditions already embodies this average. A covariate model can add information only where the operating state differs between the period used to estimate the rate and the period to be predicted, or between pumps. It is this condition that Section~\ref{sec:6.5} tests.

\section{Operating-state formulation for small borehole pumps}
\label{sec:4}

\subsection{Position of the original formulation}
\label{sec:4.1}

The following definition holds:
\begin{equation}
\begin{split}
\Psi(\Omega) &= \left(\frac{H}{H_{0}}\right)^{\alpha}\left(\frac{Q}{Q_{0}}\right)^{\beta}\left(\frac{\TDS}{\TDS_{0}}\right)^{\gamma},\\
\lambda_{\mathrm{eff}} &= \lambda_{0}\Psi(\Omega)
\end{split}
\label{eq:6}
\end{equation}

\noindent where $H$ is the pump head (m), $Q$ the flow (m\textsuperscript{3}/h), TDS the total dissolved solids (mg/L), the subscript 0 denotes the reference (design) state, and $\alpha,\beta,\gamma$ are dimensionless exponents. $\Omega = (H, Q, \TDS)$ denotes the operating state pump, $\Psi(\Omega)$ is the resulting dimensionless failure-rate multiplier (equal to 1 at the reference state), $\lambda_{0}$ is the failure rate at the reference state (h\textsuperscript{$-1$}) and $\lambda_{\mathrm{eff}}$ is the effective failure rate (h\textsuperscript{$-1$}) under operating state $\Omega$.

Writing $z_{H} = \ln(H/H_{0})$, $z_{Q} = \ln(Q/Q_{0})$ and $z_{T} = \ln(\TDS/\TDS_{0})$ gives
\begin{equation}
\lambda_{\mathrm{eff}} = \exp\{\ln\lambda_{0} + \alpha z_{H} + \beta z_{Q} + \gamma z_{T}\}
\label{eq:7}
\end{equation}

\noindent Where $z_{H}$, $z_{Q}$ and $z_{T}$ are the log-transformed head, flow and TDS covariates above, and all other symbols are as in Eq.~\eqref{eq:6}

which is Eq.~\eqref{eq:3} with a constant baseline. Table~\ref{tab:2} places Eq.~\eqref{eq:7} among the standard models. Two further identities follow. The reference values cannot be identified separately from $\lambda_{0}$, because $\lambda_{0}(H/H_{0})^{\alpha} = (\lambda_{0}H_{0}^{-\alpha})H^{\alpha}$; and the exponents are elasticities, $\alpha = \partial \ln\lambda/\partial \ln H$.

\begin{table*}[t]
\centering
\caption{Relation of Eq.~\eqref{eq:7} to the standard covariate failure-rate models.}
\label{tab:2}
\small
\begin{tabularx}{\textwidth}{@{}Y{1.0}Y{0.7}Y{1.3}@{}}
\toprule
\textbf{Model} & \textbf{Hazard} & \textbf{Relation to Eq.~\eqref{eq:7}} \\
\midrule
Cox PH, covariates that are time-varying~\cite{cox1972,andersen1982} & $h_{0}(t)e^{\vbeta\T\vz(t)}$ & Eq.~\eqref{eq:7} is the case $h_{0} = \lambda_{0}$; Cox estimates $(\alpha,\beta,\gamma)$ without assuming $h_{0}$ \\
\addlinespace[2pt]
Weibull PH~\cite{jardine1987} & $\frac{k}{\eta}(t/\eta)^{k - 1}e^{\vbeta\T\vz}$ & Eq.~\eqref{eq:7} is the case $k = 1$ \\
\addlinespace[2pt]
Inverse power law (accelerated life)~\cite{nelson2009} & life $\propto S^{-\beta}$ & Eq.~\eqref{eq:7} with one stress \\
\addlinespace[2pt]
AFT / cumulative exposure~\cite{nelson1980} & $R_{0}\{\int_{0}^{t}e^{\vbeta\T\vz}\dd u\}$ & Identical to Eq.~\eqref{eq:7} for exponential $R_{0}$ \\
\addlinespace[2pt]
Handbook factors~\cite{milhdbk217f1995,jadhav2023} & $\lambda_{b}\prod_{i}\pi_{i}$ & Same multiplicative structure, tabulated factors \\
\bottomrule
\end{tabularx}

\vspace{0.5em}
\begin{minipage}{\textwidth}\footnotesize
\textbf{NB} to Table~\ref{tab:2}: $h_{0}(t)$ is the baseline hazard; $\vz$ is the covariate vector and $\vbeta$ the vector of regression coefficients; $k$ and $\eta$ are the Weibull shape and scale parameters; $S$ is the applied stress and the exponent of $S$ in the inverse power law is a stress exponent (not the flow exponent $\beta$ of Eq.~\eqref{eq:6}); $R_{0}$ is the baseline reliability function; $\lambda_{b}$ is the handbook base failure rate and $\pi_{i}$ are the multiplicative adjustment factors (e.g. for stress, environment and quality)~\cite{milhdbk217f1995,jadhav2023}.
\end{minipage}
\end{table*}

Whatever novelty Eq.~\eqref{eq:6} possesses, then, cannot lie in its multiplicative form. The remainder of this section asks a more useful set of questions: which covariates are admissible for a borehole pump, what physics says about the exponents, and which terms Eq.~\eqref{eq:6} omits.

\subsection{Head and flow are tied by the pump and system curves}
\label{sec:4.2}

At speed ratio $n = N/N_{0}$ where $N$ is the rotational speed of the pump and $N_{0}$ its rated speed, the affinity laws give $Q \propto n$ and $H \propto n^{2}$~\cite{gulich2020}. Approximating the pump curve as $H = n^{2}H_{sh} - cQ^{2}$ and the system curve as $H = H_{st}(t) + kQ^{2}$, where the static head $H_{st}$ contains the depth to the water table, the operating point is
\begin{equation}
Q = \sqrt{\frac{n^{2}H_{sh} - H_{st}}{c + k}}, \qquad H = H_{st} + kQ^{2}
\label{eq:8}
\end{equation}

\noindent Where $H_{sh}$ is the shut-off head of the pump at rated speed (m), $H_{st}(t)$ is the static head (m), $c$ is the pump-curve coefficient and $k$ is the system (pipe-friction) coefficient, both in m/(m\textsuperscript{3}/h)\textsuperscript{2}. The system coefficient $k$ is unrelated to the Weibull shape parameter $k$ of section~\ref{sec:3.2}.

Two consequences follow. At fixed speed, $H$ and $Q$ are both functions of the single driver $H_{st}$ and move in opposite directions. In a friction-dominated system ($H_{st} \rightarrow 0$), $H \propto Q^{2}$ and Eq.~\eqref{eq:6} collapses to $\Psi = (Q/Q_{0})^{2\alpha + \beta}$, so that only the combination $2\alpha + \beta$ could ever be estimated. Operating scenarios must therefore be generated from Eq.~\eqref{eq:8} instead of varying $H$ and $Q$ independently.

\begin{figure*}[t]
\centering
\includegraphics[width=\textwidth]{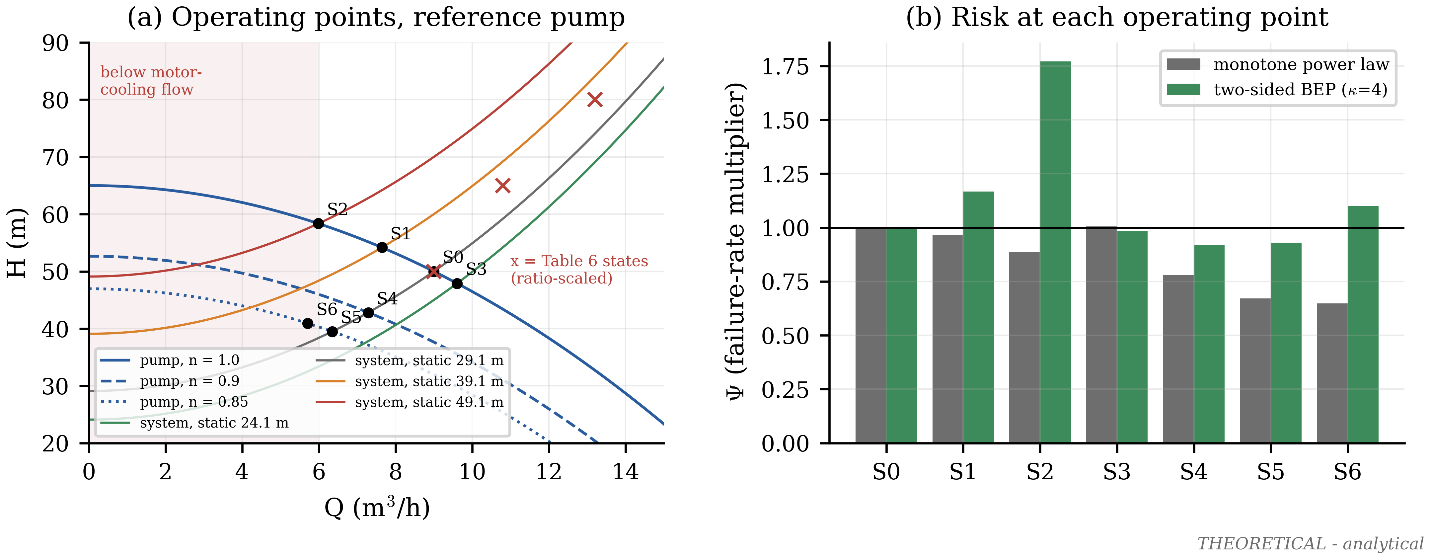}
\caption{Reference 4-inch submersible pump (SP 9 class). (a) Pump curves at three speeds, system curves at four static heads and the operating points S0--S6 (S0--S3 grid, fixed speed; S4--S6 solar, variable speed); the shaded band lies below the motor-cooling flow; crosses mark the states of Table~\ref{tab:6} scaled to this pump. (b) The Failure-rate multiplier at every operating point under the monotone power law and the two-sided BEP form (variables in Section~\ref{sec:4.2}).}
\label{fig:2}
\end{figure*}

We are not aware of any reference that identified the pump models used in individual boreholes within the study area. The NGA records of the pumping tests had a pump type for only two boreholes, and both of them were submersible. The borehole casings were 152--165 mm and could accommodate 4-inch multi-stage submersibles of the type used as the example of pump choice in Western Cape groundwater guidance~\cite{conrad2019}. The national guidance on groundwater scheme development offers a broader context~\cite{pietersen2022}. A representative reference pump of this class (Grundfos SP 9 type;~\cite{grundfos}) was therefore adopted, with its BEP at 9 m\textsuperscript{3}/h and 50 m, a shut-off head of 65 m (an assumed ratio of 1.3), and a design static head of 29.1 m, being the median static level of 9.1 m plus an assumed delivery head of 20 m. Two power configurations are distinguished: grid supply at fixed speed and solar photovoltaic supply through a variable-speed drive, in which speed falls with irradiance. It is the solar configuration that matters for off-grid camps. Motors of this class also require a minimum flow velocity past the motor for cooling; taking the manufacturer's 0.15 m/s~\cite{grundfos} for a 95 mm motor in a 152 mm casing gives about 6.0 m\textsuperscript{3}/h, which we treat as the low-flow limit of safe operation. Fig.~\ref{fig:2} and Table~\ref{tab:3} apply Eq.~\eqref{eq:8} to this pump. On it, the moderate and severe states of Table~\ref{tab:6} (65 m with 18 m\textsuperscript{3}/h; 80 m with 22 m\textsuperscript{3}/h) would require 1.15 and 1.31 times rated speed; the comparison is made in ratio form and is therefore independent of pump size.

\begin{table*}[t]
\centering
\caption{Operating points of the reference pump and the resulting failure-rate multipliers (reference 4-inch submersible; TDS at reference; $\alpha = 0.8$, $\beta = 0.6$; two-sided form with $\kappa = 4$; cooling flow as in Section~\ref{sec:4.2}; $q$ is the relative flow defined in Eq.~\eqref{eq:9}).}
\label{tab:3}
\small
\setlength{\tabcolsep}{4pt}
\begin{tabularx}{\textwidth}{@{}L*{4}{C{12mm}}C{8mm}C{16mm}C{16mm}C{18mm}@{}}
\toprule
\textbf{Scenario} & \textbf{Static head (m)} & \textbf{Speed ratio} & \textbf{$\bm{Q}$ (m\textsuperscript{3}/h)} & \textbf{$\bm{H}$ (m)} & \textbf{$\bm{q}$} & \textbf{$\bm{\Psi}$ monotone} & \textbf{$\bm{\Psi}$ two-sided} & \textbf{Below cooling flow} \\
\midrule
S0 Design point (BEP), grid & 29.1 & 1.00 & 9.0 & 50.0 & 1.00 & 1.00 & 1.00 & no \\
\addlinespace[2pt]
S1 Water level 10 m deeper, grid & 39.1 & 1.00 & 7.6 & 54.2 & 0.85 & 0.97 & 1.17 & no \\
\addlinespace[2pt]
S2 Water level 20 m deeper, grid & 49.1 & 1.00 & 6.0 & 58.4 & 0.67 & 0.89 & 1.77 & no \\
\addlinespace[2pt]
S3 Water level 5 m shallower, grid & 24.1 & 1.00 & 9.6 & 47.9 & 1.07 & 1.00 & 0.98 & no \\
\addlinespace[2pt]
S4 Solar, speed 0.90 & 29.1 & 0.90 & 7.3 & 42.8 & 0.90 & 0.78 & 0.92 & no \\
\addlinespace[2pt]
S5 Solar, speed 0.85 & 29.1 & 0.85 & 6.3 & 39.5 & 0.83 & 0.67 & 0.93 & no \\
\addlinespace[2pt]
S6 Solar 0.85 + seasonal drawdown 3.4 m & 32.5 & 0.85 & 5.7 & 40.9 & 0.75 & 0.65 & 1.10 & yes \\
\bottomrule
\end{tabularx}
\end{table*}

\subsection{Bidirectional dependence on flow}
\label{sec:4.3}

In the event of positive exponents, Eq.~\eqref{eq:6} gives a prediction of lower risk whenever flow falls. The operation of a centrifugal pump does not follow this pattern. Its operation well below BEP brings recirculation and higher hydraulic loads. On the contrary, operation higher above it sets up cavitation and high radial forces, which cause risk to increase on both sides of BEP~\cite{gulich2020,stepanoff1957,hydraulicinstitute2017}. The flow term is supplanted by a double-sided term in the relative flow $q = \frac{Q}{nQ_{\mathrm{BEP}}}$ where: $Q_{\mathrm{BEP}}$ is the flow at the best efficiency point BEP at rated speed:
\begin{equation}
\lambda(t) = \lambda_{0}\left(\frac{H}{H_{0}}\right)^{\alpha}\exp\{\kappa(q - 1)^{2}\}\left(\frac{\TDS}{\TDS_{0}}\right)^{\gamma}
\label{eq:9}
\end{equation}

\noindent Where: where $\lambda(t)$ is the failure rate at time $t$ (h\textsuperscript{$-1$}), equivalent to $\lambda_{\mathrm{eff}}$ in Eq.~\eqref{eq:6}; $\kappa \geq 0$ is the dimensionless curvature of the two-sided BEP term ($\kappa = 0$ removes the flow effect); and the remaining symbols are as defined for Eq.~\eqref{eq:6}.

Eq.~\eqref{eq:9} remains log-linear in its parameters, with covariates $z_{H}$, $z_{B} = (q - 1)^{2}$ and $z_{T}$. The curvature $\kappa$ depends on pump design and must be taken from pump test data or estimated from failure records. Fig.~\ref{fig:2}b makes the difference plain: when the water table falls by 20 m (S2) the monotone law returns $\Psi = 0.89$, that is, lower risk, whereas Eq.~\eqref{eq:9} with $\kappa = 4$ returns $\Psi = 1.77$.

\subsection{Physical bounds on the exponents}
\label{sec:4.4}

The power law is best read as a local, log-linear approximation to competing failure mechanisms. The hazard is then written as a total over mechanisms with nominal shares $w_{m}$ ($\sum w_{m} = 1$),
\begin{equation}
\begin{split}
\lambda = \lambda_{0}\Biggl[\, w_{0} &+ w_{b}\,n\left(\frac{F}{F_{0}}\right)^{p} + w_{e}\left(\frac{Q}{Q_{0}}\right)^{m}\\
&+ w_{r}\,e^{\kappa(q - 1)^{2}} \Biggr]
\end{split}
\label{eq:10}
\end{equation}

\noindent where $w_{0}$, $w_{b}$, $w_{e}$ and $w_{r}$ are the nominal shares of the reference-state failure rate attributable to background (load-independent) causes, bearing fatigue, erosive wear and off-BEP recirculation/cavitation, respectively ($w_{0} + w_{b} + w_{e} + w_{r} = 1$); $F$ is the axial hydraulic thrust on the bearings and $F_{0}$ its reference value (N); $p$ is the bearing load--life exponent; $m$ is the erosion velocity exponent; $n$ is the speed ratio; and $\kappa$ and $q$ are as in Eq.~\eqref{eq:9}. The subscript $m$ in $w_{m}$ indexes the mechanisms and is unrelated to the exponent $m$.

The load-life relationship for rolling bearings $L_{10} = (C/F)^{p}$ million revolutions, where $L_{10}$ is the basic rating life at 90\% reliability and $C$ is the basic dynamic load rating of the bearing (N), with $p = 3$ for ball and $p = 10/3$ for roller bearings~\cite{lundberg1947,iso2812007}, implies an hourly hazard that is proportional to $nF^{p}$; according to~\cite{gulich2020} in several-stage borehole pumps the axial hydraulic thrust $F$ scales with head~\cite{gulich2020}. Sand-laden water can cause erosive wear. Finnie's analysis offers a wear rate that increases approximately with the square of particle velocity~\cite{finnie1960}; we allow $m = 2$--3 to reflect uncertainty about the material and particle regime, and the passage velocity scales with $Q$. Differentiating $\ln\lambda$ at the reference point gives:
\begin{equation}
\alpha = w_{b}p, \qquad \beta = w_{e}m \; (+\,w_{b} \text{ under variable speed})
\label{eq:11}
\end{equation}

\noindent where $\alpha$ and $\beta$ are the local head and flow exponents of Eq.~\eqref{eq:6} evaluated at the reference point. Under variable-speed operation, the bearing term also contributes $w_{b}$ to $\beta$, because speed, and hence the bearing hazard, scales with flow ($n \propto Q$).

\begin{figure*}[t]
\centering
\includegraphics[width=\textwidth]{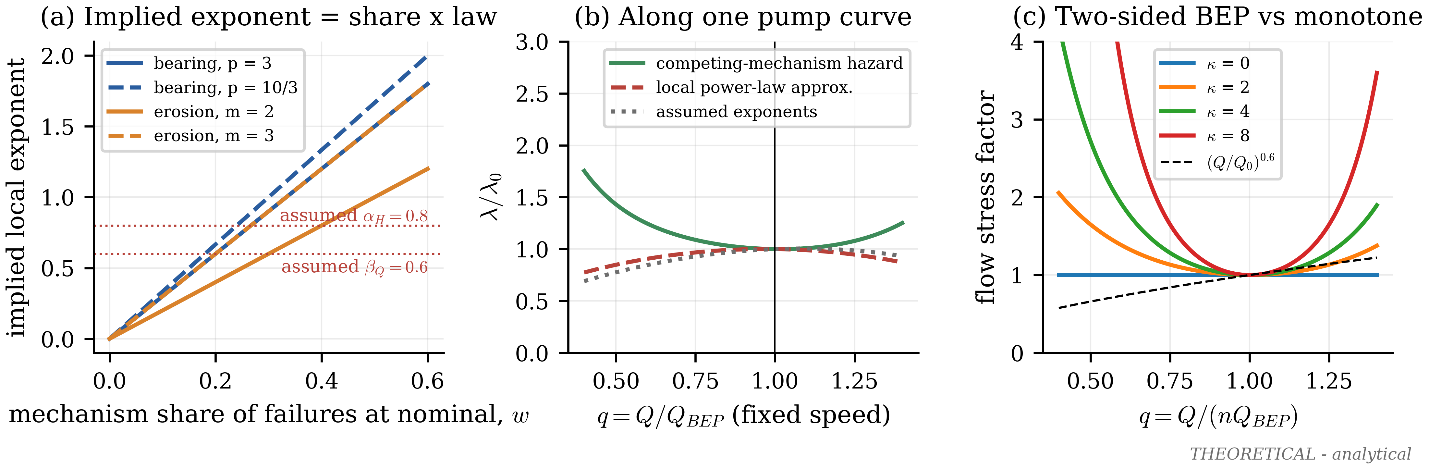}
\caption{(a) Exponents implied by Eq.~\eqref{eq:11} as functions of mechanism share; dotted lines show the exponents assumed in Table~\ref{tab:4}. (b) Competing-mechanism hazard (Eq.~\eqref{eq:10}) and its local power-law approximation along one pump curve. (c) Two-sided BEP factor for several curvatures compared with the monotone flow term.}
\label{fig:3}
\end{figure*}

The exponents are thus bounded by mechanism shares that can come only from failure-mode records (Fig.~\ref{fig:3}a). Fig.~\ref{fig:3}b shows that the power law matches Eq.~\eqref{eq:10} near the reference point but fails to register the rise in risk at part load.

\subsection{Total dissolved solids}
\label{sec:4.5}

Scaling and corrosion are governed by the saturation state of the water, which depends on calcium, alkalinity, pH and temperature and is conventionally summarised by the Langelier and Ryznar indices~\cite{langelier1936,ryznar1944}, not by TDS alone. TDS of 250--850 mg/L is, moreover, fresh water. There exists no physical law yields $\gamma$. It is retained in Eq.~\eqref{eq:9} only as an empirical term for estimation from failure records, and where water chemistry is quantified a saturation index would be the physically preferable covariate.

\subsection{Intermittent operation}
\label{sec:4.6}

The operating state $\Omega$ describes the pump only when it runs. Intermittent solar operation affects pumps through fewer running hours and through start-stop transients. A minimal extension adds a start-count term,
\begin{equation}
\Lambda(T) = \lambda_{0}\int_{\mathrm{run}}\Psi\dd t + p_{s}N_{s}(T)
\label{eq:12}
\end{equation}

\noindent Where $\Lambda(T)$ is the cumulative hazard, i.e. the expected number of failures, over a calendar period of length $T$ (h) (not the time to failure $T$ of Eq.~\eqref{eq:1}); the integral is taken over the running time only; $N_{s}$ is the number of starts and $p_{s}$ the probability of failure per start. $p_{s}$ has no supporting data; the values used in Section~\ref{sec:6.7} are illustrative only. According to~\cite{carroll2026}, intermittent operation also changes the performance of treatment units downstream of the pump, which is beyond the scope of the model. The model does not cover intermittency through mechanisms such as maintenance interval, dry running and voltage excursions.

\subsection{Availability and Repair}
\label{sec:4.7}

The first failure of a pump is described by $R(t)$ and the mean time to failure (MTTF). For a pump that is repairable, the alternating renewal process offers steady-state availability~\cite{ascher2008,rausand2003}.
\begin{equation}
A = \frac{\mathrm{MTTF}}{\mathrm{MTTF} + \mathrm{MTTR}}
\label{eq:13}
\end{equation}

\noindent where $A$ is the steady-state availability (fraction of time the pump is operable), MTTF is the mean time to failure (h) and MTTR is the mean time to restore service, including any wait for spares (h). A repairable pump therefore experiences approximately $\frac{t}{(\mathrm{MTTF} + \mathrm{MTTR})}$ failures over a long period $t$. Formulas for the classical availability may be biased when failures are not memoryless~\cite{castracani2026}, which is another reason to estimate the baseline shape from the data. The scope of this research remains the failure rate of a single pump; Eq.~\eqref{eq:13}, is used only to show how a change in failure rate translates into availability.

\section{Data and methods}
\label{sec:5}

\subsection{Real data and evidence classes}
\label{sec:5.1}

Two exports from the National Groundwater Archive (NGA) of the Department of Water and Sanitation (DWS), South Africa, were available for a bounding box covering the Cape Winelands District and its surroundings, the study area of the wider research: a pumping-test file and a water-level file listing the same 6,330 sites, of which 3,178 carry water-level measurements. No data dictionary was supplied; the water level was taken to be the depth to water below ground level (m), which is consistent with the recorded range. Only readings with the status ``\emph{Static Water Level''} were used, and readings flagged as affected by pumping, suspect, dry, obstructed or artesian were excluded. Repeated measurements at the same borehole were not treated as independent. Trends were estimated on annual medians per borehole with the Theil--Sen slope and the Mann--Kendall test~\cite{mann1945,sen1968}, subject to the Benjamini--Hochberg correction~\cite{benjamini1995}, and between- and within-borehole variance were separated with a one-way random-effects decomposition.

Every reported quantity belongs to one of three classes: \emph{empirical} (computed from the two CSV files from the NGA), \emph{theoretical} (an analytical result, or a deterministic consequence of stated assumed inputs), or \emph{synthetic} (a simulation study in which failure times are generated from known parameters). Synthetic failure times are never presented as field evidence. Table~\ref{tab:4} lists every assumed value.

\begin{table*}[t]
\centering
\caption{Assumed (not measured) parameters used in this study.}
\label{tab:4}
\small
\begin{tabularx}{\textwidth}{@{}Y{1.35}Y{0.95}Y{0.7}@{}}
\toprule
\textbf{Parameter} & \textbf{Value} & \textbf{Role} \\
\midrule
$\lambda_{0}$ in re-analysis & $5\times10^{-4}$ h\textsuperscript{$-1$} (MTTF 2000 h) & Illustrative; no data source \\
\addlinespace[2pt]
$\alpha,\beta,\gamma$ in re-analysis and as simulation truth & 0.8, 0.6, 1.2 & Illustrative \\
\addlinespace[2pt]
$H_{0}$, $Q_{0}$, TDS\textsubscript{0} in re-analysis & 50 m, 15 m\textsuperscript{3}/h, 250 mg/L & Nominal reference state (Table~\ref{tab:6}) \\
\addlinespace[2pt]
Diurnal head and flow amplitude; flow phase; period & 0.25, 0.35; $-\pi/4$; 24 h & Diurnal experiment (Section~\ref{sec:6.4}) \\
\addlinespace[2pt]
TDS transient: height, centre, standard deviation & 300 mg/L, 300 h, 30 h & Diurnal experiment (Section~\ref{sec:6.4}) \\
\addlinespace[2pt]
Time step; horizon & 0.5 h; 720 h & Diurnal experiment (Section~\ref{sec:6.4}) \\
\addlinespace[2pt]
Reference pump (4-inch submersible, SP 9 class): BEP; shut-off head; design static head & 9 m\textsuperscript{3}/h at 50 m; 65 m; 29.1 m & Section~\ref{sec:4.2} \\
\addlinespace[2pt]
Simulation fleet: $\lambda_{0}$; BEP flow; head above water level at design & 0.5 per operating year; 9 m\textsuperscript{3}/h; 30 m & Section~\ref{sec:5.2} \\
\addlinespace[2pt]
Shut-off/BEP head ratio; specific capacity; friction share & 1.30; 3 m\textsuperscript{3}/h per m; 0.30 & Section~\ref{sec:5.2} \\
\addlinespace[2pt]
Solar speed amplitude; TDS log-sd between/within pumps & 0.08; 0.35/0.10 & Section~\ref{sec:5.2} \\
\addlinespace[2pt]
Weibull shape (scenario S2); BEP curvature $\kappa$ (scenario S3) & 2.0; 4.0 & Section~\ref{sec:5.4} \\
\addlinespace[2pt]
Failure probability per start $p_{s}$; MTTR & $10^{-4}$, $5\times10^{-4}$; 24, 168, 336 h & Section~\ref{sec:6.7} \\
\bottomrule
\end{tabularx}
\end{table*}

\subsection{Operating-state simulator driven by measured water levels}
\label{sec:5.2}

Boreholes with at least 60 consecutive months of static water-level data (monthly medians, with gaps of up to three months filled forward) supplied the static-head driver. Each simulated pump was installed in a randomly selected borehole and window and sized so that its BEP matched the design duty at the water level of the installation month; its operating point was then solved from Eq.~\eqref{eq:8} month by month with the measured water level. Months in which the pump could deliver no flow (deadhead or dry running) were held at 30\% of BEP flow and counted. Four observation designs were compared: \textbf{D-avail}, fixed speed with TDS unobserved, which corresponds to what the available data can describe; \textbf{D-vsd}, solar variable speed with TDS unobserved; \textbf{D-mon}, variable speed with head, flow and TDS logged; and \textbf{D-rig}, independent factorial levels as in an accelerated-life test rig.

\subsection{Identifiability}
\label{sec:5.3}

For the exponential PH model with piecewise-constant covariates, the expected Fisher information is $\mathcal{I}(\vtheta) = D\,\mathbf{M}$, where $D$ is the number of failures, $\vtheta = (\ln\lambda_{0}, \alpha, \beta, \gamma)\T$ is the vector of model parameters, and $\mathbf{M} = E_{w}[\widetilde{\vz}{\widetilde{\vz}}\T]$ is the covariate second-moment matrix ($\widetilde{\vz}$ including the intercept) weighted by the expected failure intensity; $E_{w}[\,\cdot\,]$ denotes this intensity-weighted expectation over operating states, $\widetilde{\vz}$ is the vector of log-covariates augmented with a leading 1 for the intercept, and $\top$ denotes the transpose. The number of failures needed for a target standard error $s$ of exponent $j$ (where $j$ indexes the parameters in $\vtheta$) is then $(\mathbf{M}^{-1})_{jj}/s^{2}$, where $(\mathbf{M}^{-1})_{jj}$ is the $j$-th diagonal element of the inverse of $\mathbf{M}$. For every design the best- and worst-identified combinations of $\alpha$ and $\beta$ and the rank of $\mathbf{M}$ were computed. Profile log-likelihood surfaces over $(\alpha,\beta)$ were calculated exactly, since the intercept can be profiled out in closed form~\cite{raue2009}. A Monte-Carlo study (200 replicates per design and fleet size; fleets of 40--640 pumps across 60 months) recorded bias, root-mean-square error (RMSE) and coverage of 95\% Wald intervals.

\begin{figure*}[t]
\centering
\includegraphics[width=\textwidth]{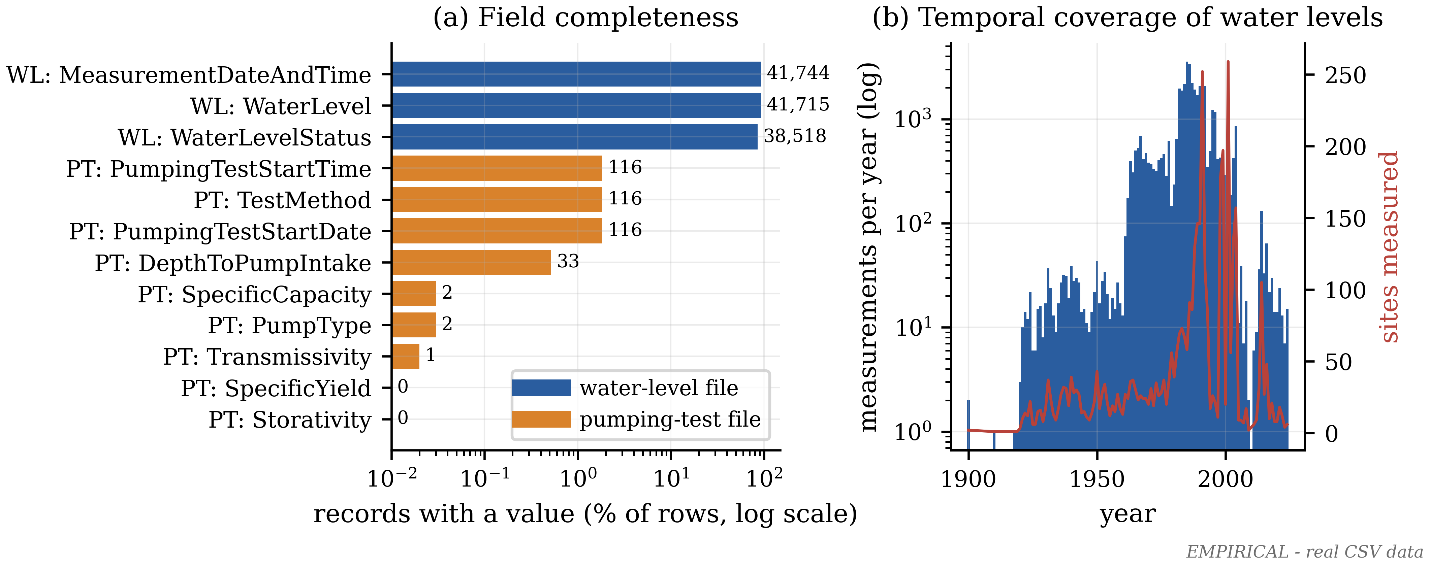}
\caption{(a) Completeness of every field in the two NGA files (log scale; counts beside bars). (b) Water-level measurements per year and number of sites measured.}
\label{fig:4}
\end{figure*}

\subsection{Model comparison on same operating data}
\label{sec:5.4}

Seven models were fitted to identical long-format data, that is, [start, stop] intervals with time-varying covariates: (A) exponential; (B) Weibull; (C) Cox PH with time-varying covariates~\cite{andersen1982}; (D1) Weibull PH; (D2) lognormal cumulative-exposure AFT; (E) the power law, Eq.~\eqref{eq:7}; and (E2) the two-sided BEP form, Eq.~\eqref{eq:9}. The pumps were split in the ratio 70/30 into calibration and held-out tests, abiding by the data-splitting and out-of-sample checks recommended for Cox models of engineering assets~\cite{bharat2018}. The performance was quantified by the held-out negative log-likelihood per failure (parametric models), Harrell's concordance index~\cite{harrell1982}, and the Akaike information criterion (AIC) on the calibration data. Three known truths were simulated in design D-mon with 400 pumps and 20 replicates: in S1 the power law is correct; in S2 failures follow Weibull wear-out ($k = 2$) with the same covariates; and in S3 the flow effect is two-sided ($\kappa = 4$). The same function runs, unaltered, on real failure records supplied in the format distributed with the code.

\subsection{Analysis of the experiments}
\label{sec:5.5}

The static and diurnal experiments were run from the code with each parameter stated (Table~\ref{tab:4}). The 30-day reliability gap was decomposed into the contributions of the diurnal cycles and of the TDS transient, and was then subjected to one-at-a-time ranges, to variance-based (Sobol) indices over nine inputs (six profile parameters and the three exponents) with $N = 1024$ base samples~\cite{saltelli2010}, to a time-step convergence check and to variation of $\lambda_{0}$.

\begin{figure*}[t]
\centering
\includegraphics[width=\textwidth]{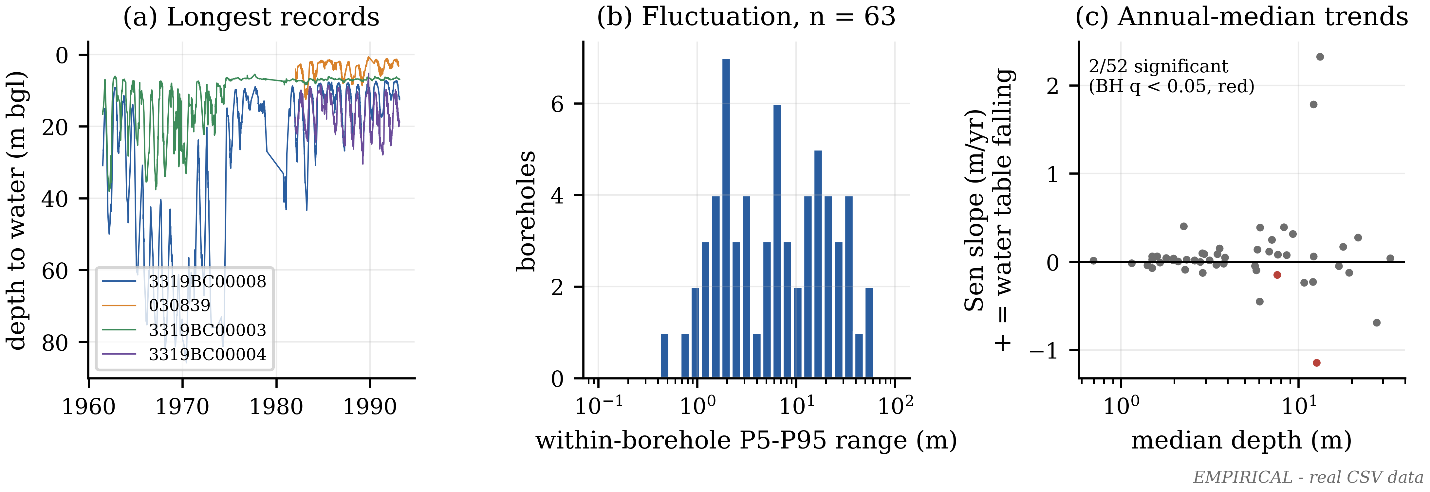}
\caption{Static water levels measurement: (a) the four longest records; (b) within-borehole 5th--95th percentile range; (c) Theil--Sen slopes of annual medians (red: significant after Benjamini--Hochberg correction).}
\label{fig:5}
\end{figure*}

\begin{table}[t]
\centering
\caption{Identifiability of the exponents under four observation designs (expected information per failure).}
\label{tab:5}
\footnotesize
\setlength{\tabcolsep}{3pt}
\begin{tabularx}{\columnwidth}{@{}lC{9mm}C{12mm}LLL@{}}
\toprule
\textbf{Design} & \textbf{Rank (of~4)} & \textbf{corr ($\bm{\widehat{\alpha},\widehat{\beta}}$)} & \textbf{Failures for SE($\bm{\alpha}$) $\bm{\leq}$ 0.25} & \textbf{Failures for SE($\bm{\beta}$) $\bm{\leq}$ 0.25} & \textbf{Failures for SE($\bm{\gamma}$) $\bm{\leq}$ 0.25} \\
\midrule
D-avail & 3 & 0.83 & 8,211 & 1,715 & not identifiable \\
D-vsd & 3 & $-$0.14 & 1,174 & 149 & not identifiable \\
D-mon & 4 & $-$0.12 & 1,147 & 145 & 121 \\
D-rig & 4 & $-$0.03 & 410 & 254 & 141 \\
\bottomrule
\end{tabularx}
\end{table}

\subsection{Verification and reproducibility}
\label{sec:5.6}

The framework includes symbolic and numerical checks, such as unity of $\Psi$ at the reference state, the consistency of the hazard and survival functions, bounds on $R$ and a monotone cumulative hazard. Together with the identity in Eqs.~\eqref{eq:6} and~\eqref{eq:7}, the framework serves as a code verification~\cite{oberkampf2010,rohatgi2022}. These checks, combined with the reduction to the exponential model at the reference state, are correct by construction. They provide a verification that the code implements the equations. What they cannot demonstrate is the behaviour of the real pumps, which demands a comparison with observed failures~\cite{coleman2018}. The analysis runs in a single Python notebook (Python v3.13 with NumPy 2.4, SciPy 1.16, lifelines 0.30, pandas 2.2, matplotlib 3.10~\cite{davidsonpilon2019} and SymPy) with a fixed random seed (20261126); two complete runs produced identical tables. The two input files are identified by their SHA-256 checksums in the run manifest distributed with the code.

\section{Results}
\label{sec:6}

\subsection{The contents of the real data}
\label{sec:6.1}

The water-level file holds 41,715 measurements at 3,178 sites, of which 38,385 at 1,129 sites carry the status \emph{Static Water Level} (Fig.~\ref{fig:4}). The pumping-test file holds 116 dated tests, 33 intake depths, 2 specific-capacity values, a single transmissivity and no storativity or specific-yield values. Neither file contains failure or repair events, censoring times, operating hours, starts, pump discharge, pump head or water chemistry. No covariate failure-rate model, Eq.~\eqref{eq:6} included, can therefore be calibrated or validated on these data. What they can supply is the static-head component of the system curve.

\begin{figure*}[t]
\centering
\includegraphics[width=\textwidth]{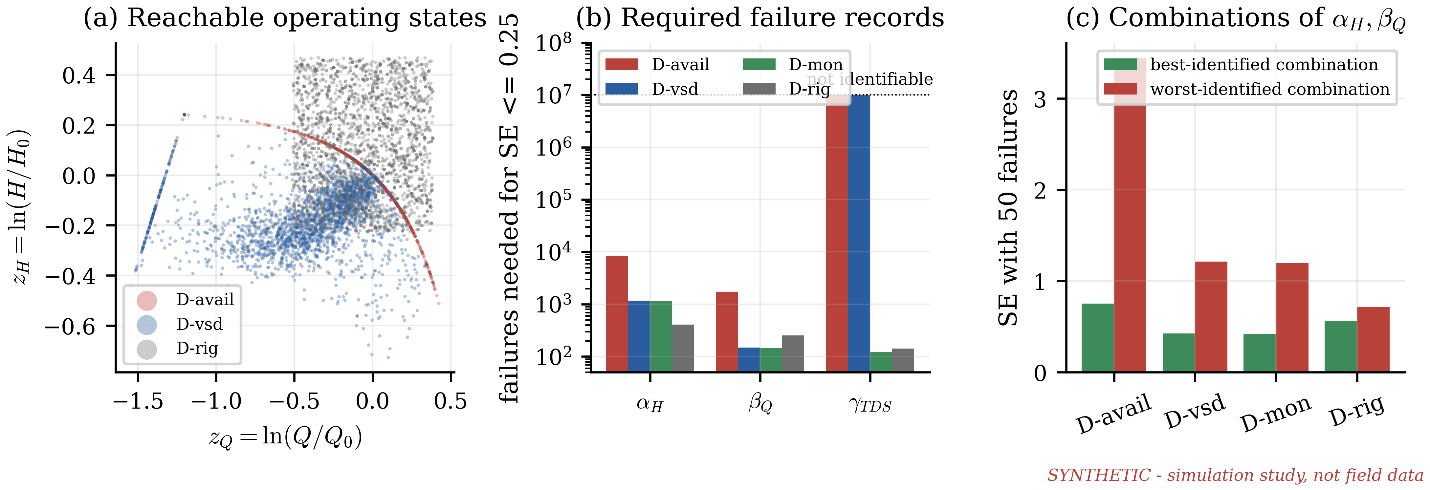}
\caption{(a) Operating states reachable on the pump curve under measured water-level variation (the straight line at the left comprises months clipped at deadhead or dry running). (b) Failures needed for a standard error of 0.25 on each exponent. (c) Standard error with 50 failures of the best- and worst-identified combinations of $\alpha$ and $\beta$.}
\label{fig:6}
\end{figure*}

\begin{figure*}[t]
\centering
\includegraphics[width=\textwidth]{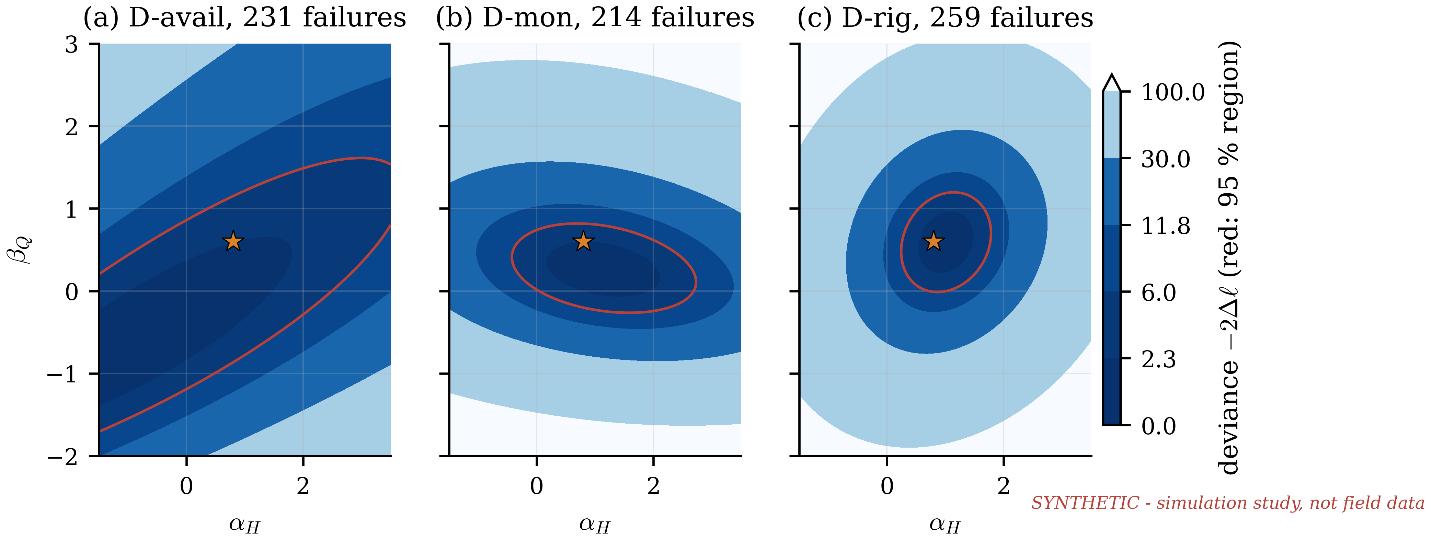}
\caption{Profile log-likelihood of $(\alpha,\beta)$ for fleets that were simulated; red contour: approximate 95\% region; star: true value.}
\label{fig:7}
\end{figure*}

\subsection{Groundwater-level behaviour}
\label{sec:6.2}

Among the 63 boreholes with at least 24 static readings spanning five years or more, the median within-borehole range between the 5th and 95th percentiles was 6.0 m, and some boreholes exceeded 50 m (Fig.~\ref{fig:5}). Between-borehole differences accounted for 64\% of the variance of annual medians, and only 2 of the 52 boreholes tested showed a significant monotonic trend after correction. Water-level variation in these records is thus predominantly seasonal and between sites; for a pump sized at installation, its effect is to move the operating point along the pump curve. These are results about the resource and the state of operation; they did not mention anything about pump failure.

\begin{figure*}[t]
\centering
\includegraphics[width=\textwidth]{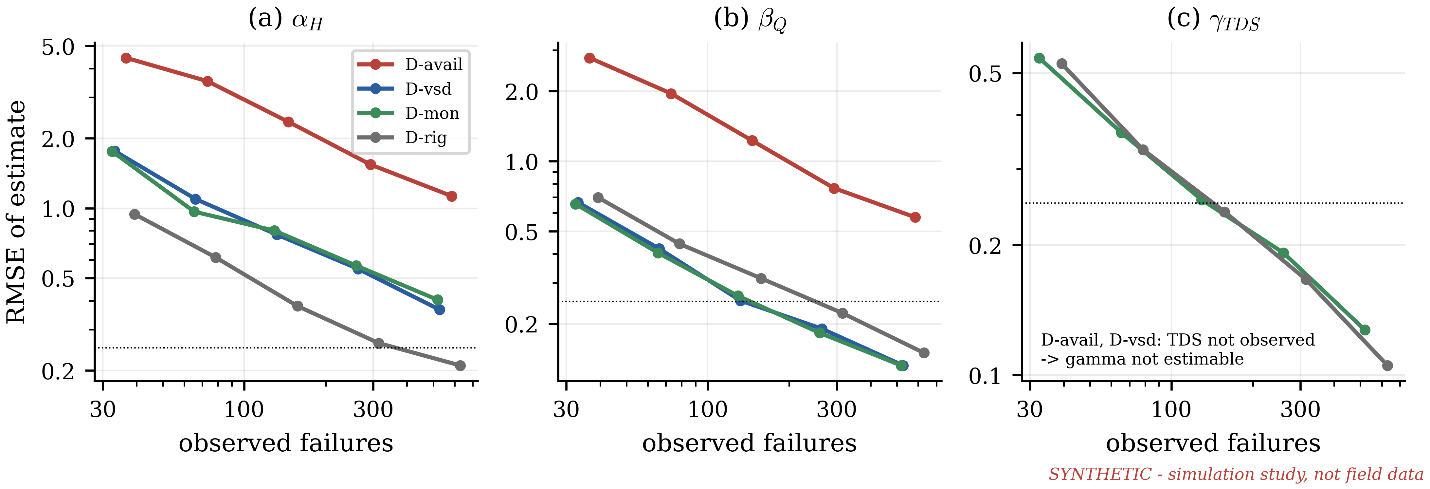}
\caption{Monte-Carlo RMSE of every exponent vs number of failures; dotted line; 0.25}
\label{fig:8}
\end{figure*}

\begin{table*}[t]
\centering
\caption{Static states for illustration}
\label{tab:6}
\small
\begin{tabularx}{\textwidth}{@{}l*{8}{>{\centering\arraybackslash}X}@{}}
\toprule
\textbf{State} & \textbf{$\bm{H}$ (m)} & \textbf{$\bm{Q}$ (m\textsuperscript{3}/h)} & \textbf{TDS (mg/L)} & \textbf{$\bm{\Psi}$} & \textbf{MTTF (h)} & \textbf{$\bm{R}$(1000 h)} & \textbf{$\bm{R}$ ratio at 1000 h} & \textbf{TDS share of ln$\bm{\Psi}$ (\%)} \\
\midrule
Nominal & 50 & 15 & 250 & 1.00 & 2,000 & 0.607 & 1.0 & -- \\
Moderate & 65 & 18 & 450 & 2.79 & 718 & 0.248 & 2.4 & 69 \\
Severe & 80 & 22 & 850 & 7.96 & 251 & 0.019 & 32.4 & 71 \\
\bottomrule
\end{tabularx}
\end{table*}

\subsection{Identifiability of the exponents}
\label{sec:6.3}

Table~\ref{tab:5} and Fig.~\ref{fig:6} summarise the information analysis. In D-avail, the information matrix has rank 3 out of 4, indicating that TDS is unobserved, so $\gamma$ cannot be estimated. Head and flow move together along the pump curve, with a correlation $-0.83$, and the estimators of $\alpha$ and $\beta$ are correlated at 0.83. A total of 8,211 failures would be required to bring the standard error of $\alpha$ down to 0.25. Variable speed decorrelates for the head and flow and reduces this to about 1,174; monitoring TDS then enables $\gamma$ estimable with approximately 121 failures. Even an accelerated-life test rig with independent factor levels needs about 410 failures for $\alpha$, because the acceptable range of head is narrow.

The profile likelihood tells the same story (Fig.~\ref{fig:7}). With a comparable number of failures, D-avail produces a long ridge, whereas D-mon and D-rig produce closed regions. The Monte-Carlo study (Fig.~\ref{fig:8}) agrees with the information analysis: with about 585 failures in D-avail the RMSE of $\alpha$ is 1.13, while with about 519 failures in D-mon it falls to 0.40, and that of $\beta$ to 0.13. The 95\% intervals of the empirical coverage lie between 90.5\% to 97.5\%.

\begin{figure*}[t]
\centering
\includegraphics[width=\textwidth]{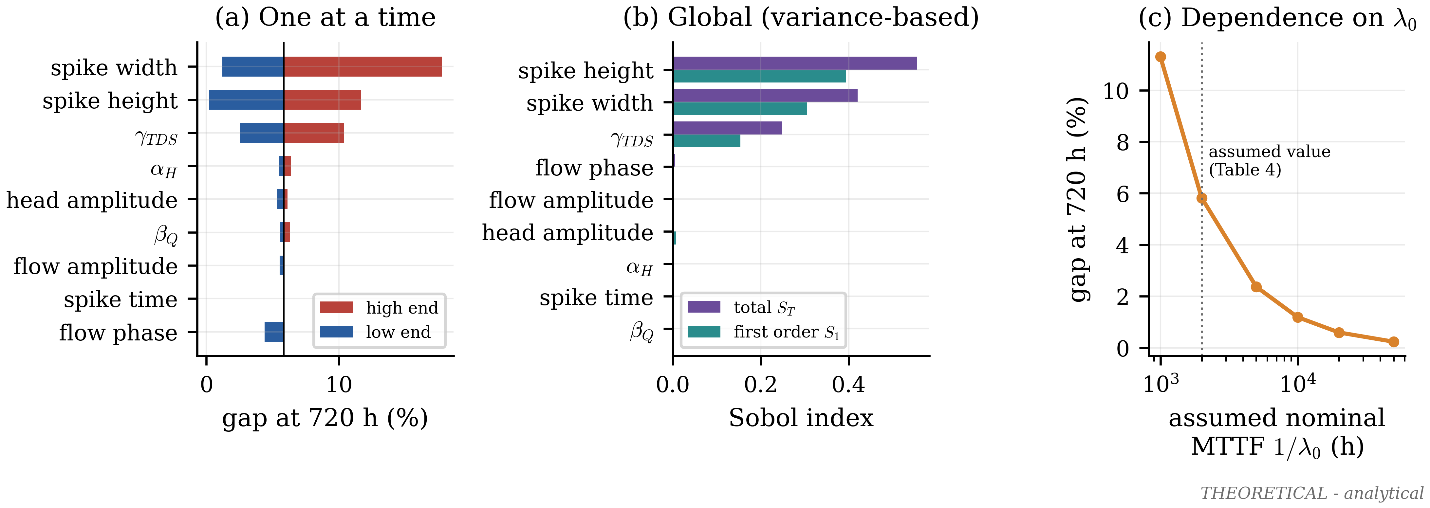}
\caption{Sensitivity of the 30-day reliability gap: (a) one-at-a-time ranges; (b) first-order and total Sobol indices over profile parameters and exponents; (c) dependence on the assumed baseline MTTF.}
\label{fig:9}
\end{figure*}

\begin{figure*}[t]
\centering
\includegraphics[width=\textwidth]{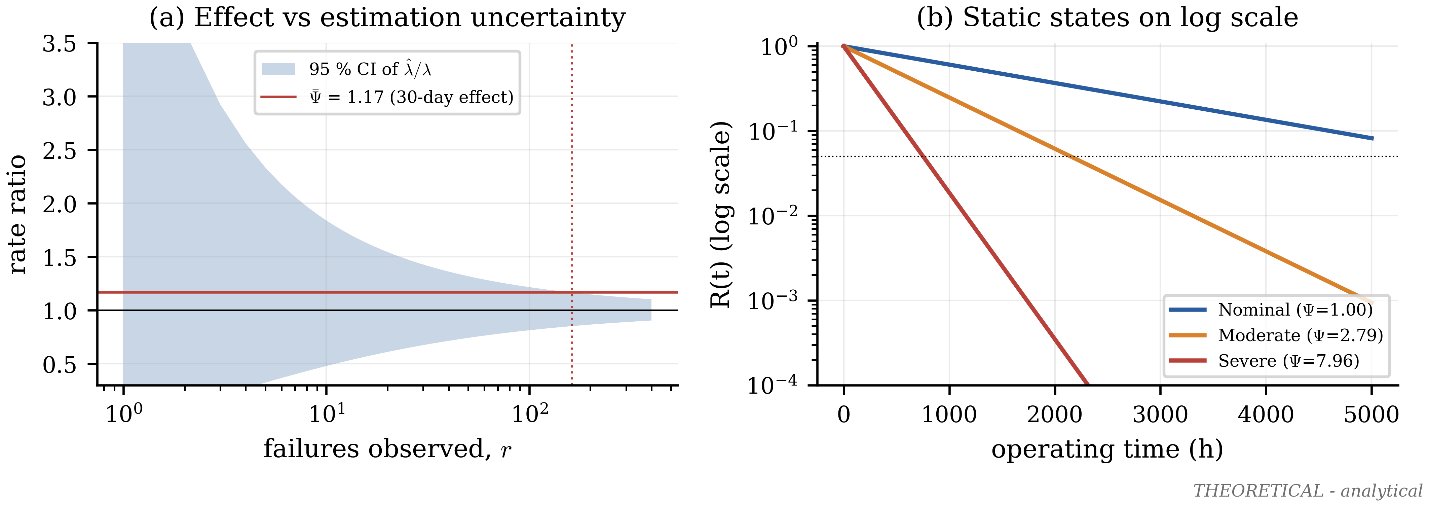}
\caption{(a) The 30-day operating-state effect ($\bar{\Psi}$) compared with the 95\% confidence interval of a failure rate estimated from $r$ failures. (b) The static states of Table~\ref{tab:6} on a logarithmic reliability scale.}
\label{fig:10}
\end{figure*}

\begin{table*}[t]
\centering
\caption{Held-out performance on simulated fleets (the average of over 20 replicates; lower negative log-likelihood is better; at which Cox has no full likelihood).}
\label{tab:7}
\small
\begin{tabularx}{\textwidth}{@{}L*{6}{C{17mm}}@{}}
\toprule
\textbf{Model} & \textbf{S1 $\bm{-\log L}$} & \textbf{S1 C} & \textbf{S2 $\bm{-\log L}$} & \textbf{S2 C} & \textbf{S3 $\bm{-\log L}$} & \textbf{S3 C} \\
\midrule
A Exponential & 2.051 & 0.500 & 1.437 & 0.500 & 1.494 & 0.500 \\
B Weibull & 2.049 & 0.500 & 1.198 & 0.500 & 1.486 & 0.500 \\
C Cox (time-varying) & -- & 0.607 & -- & 0.616 & -- & 0.645 \\
D1 Weibull-PH & 1.962 & 0.607 & 1.078 & 0.617 & 1.254 & 0.645 \\
D2 Lognormal AFT (cum. exposure) & 2.046 & 0.606 & 1.179 & 0.613 & 1.322 & 0.645 \\
E Proposed power-law & 1.955 & 0.607 & 1.376 & 0.612 & 1.252 & 0.645 \\
E2 Two-sided BEP & 1.959 & 0.610 & 1.385 & 0.614 & 1.243 & 0.640 \\
\bottomrule
\end{tabularx}
\end{table*}

\begin{figure*}[t]
\centering
\includegraphics[width=\textwidth]{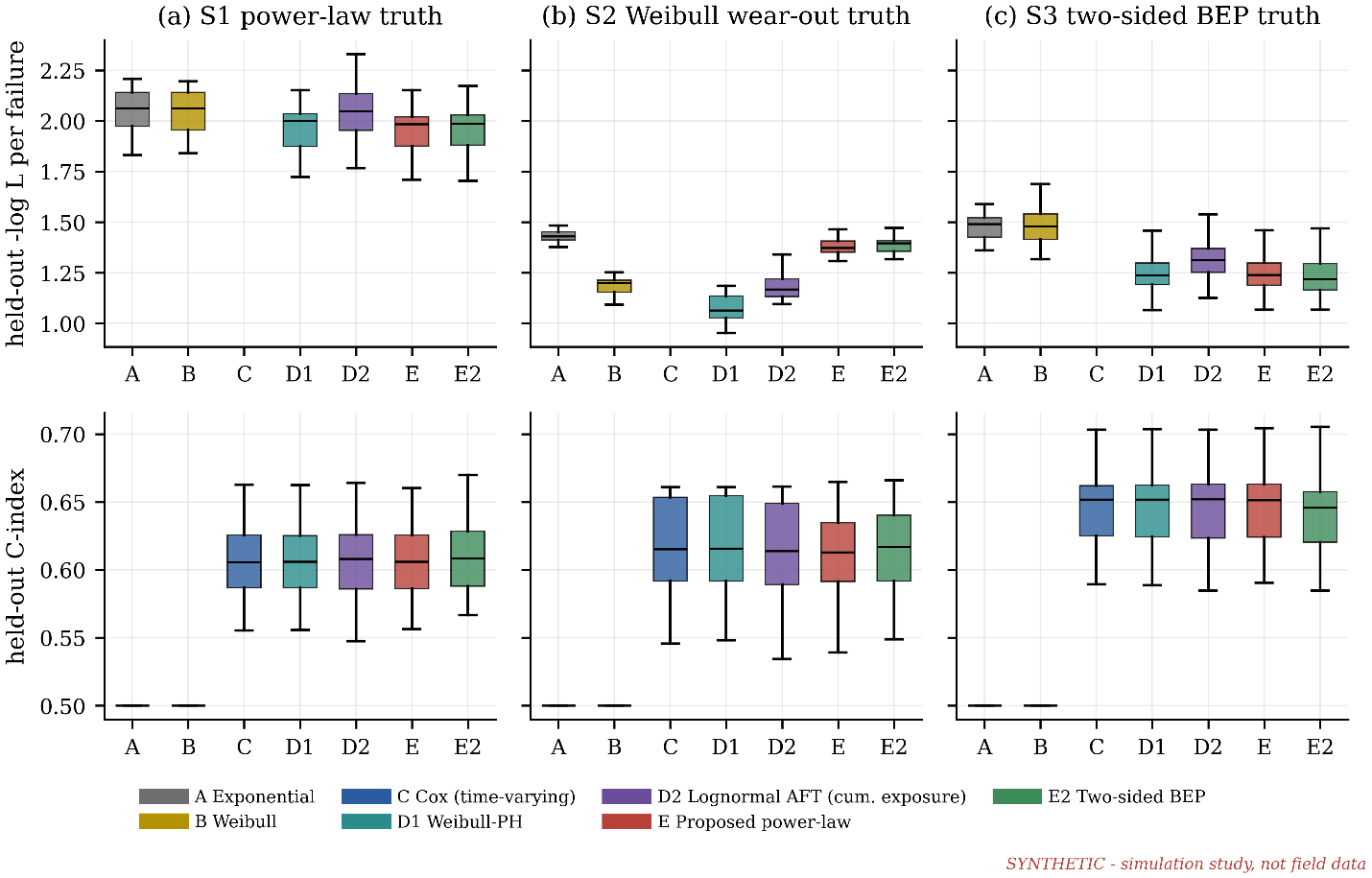}
\caption{Held-out negative log-likelihood per failure (top) and concordance (bottom) for seven models fitted to identical time-varying operating data under three known truths. Model letters as in Section~\ref{sec:5.4}.}
\label{fig:11}
\end{figure*}

\subsection{Re-analysis of the experiments}
\label{sec:6.4}

\textbf{Static states.} Table~\ref{tab:6} shows an illustrative table, the values are not empirical. In the severe state, TDS changes 3.4-fold, head 1.6-fold and flow 1.47-fold; the failure-rate ratio is 7.96 and 71\% of $\ln\Psi$ derives from the TDS term. The frequently quoted factor of 32 is merely the ratio of reliabilities at 1000 h, $\exp\{\lambda_{0}t(\Psi - 1)\}$; with $t = 1000$ h; it depends on the chosen time and on $\lambda_{0}$ and is not a property of the model. Reliability in the moderate and severe states falls below 0.05 after about 2,151 h and 753 h, respectively, beyond which both curves lie close to zero and only the nominal curve remains distinct. The 38-fold range of the response surface (head 30-90 m, TDS 100 -- 1000 mg/L) is simply $3^{\alpha}10^{\gamma} = 38$; it reflects the assumed exponents and ranges rather than any property of pumps, and it is not used here as a sensitivity analysis.

\textbf{Diurnal experiment.} In this experiment the TDS transient raises TDS from 250 mg/L to a peak of 550 mg/L, i.e. 2.2 times the reference. The re-run reproduces the values: $R(720) = 0.698$ for the classical model and 0.657 for the conditioned model, a gap of 5.8\%, with $\Psi$ peaking at 3.57 and an average 1.167. On its own the TDS transient yields 5.63\% and the diurnal cycles on their own yield 0.18\%. Fig.~\ref{fig:9}b shows the Sobol analysis which attributes closely all the variance of the gap to the height and width of the transient and to $\gamma$ throughout the stated ranges the gap varies from 0.2\% to 29.3\% (5\textsuperscript{th} to 95\textsuperscript{th} percentile). It is also shown that the gap is insensitive to the time step between 0.05 and 2 h, and the right-endpoint total of the code and the trapezoidal rule concur due to the fact that the profile is periodic over the horizon. The gap does, yet, scale with $\lambda_{0}$ (Fig.~\ref{fig:9}c): for a nominal MTTF of 20 000h it is only 0.6\%. The 5.8\% figure is therefore a consequence of the assumed transient, of $\gamma$ and of $\lambda_{0}$, and it carries no evidential weight about real pumps.

\textbf{Practical importance and equivalence.} A traditional exponential model with a re-rated constant $\bar{\Psi}\lambda_{0}$ gives the same $R(720)$ to machine precision (Section~\ref{sec:3.3}). Whether a 17\% shift in failure rate is of concern is dependent on the manner in which the field estimation is made. With $r$ failures, the exact 95\% interval for the rate ratio is about 0.32 to 2.33 for $r = 5$ and 0.61 to 1.54 for $r = 20$. Roughly 162 failures are needed before the upper threshold falls below $\bar{\Psi}$ (Fig.~\ref{fig:10}a). Fig.~\ref{fig:10}b shows the static states on a logarithmic scale. For a maintenance interval set at $R = 0.9$, the same 17\% change shortens the interval by 14\%. A maintenance decision would be altered only if the operating-state effect were known more precisely than the field rate itself.

\begin{figure*}[t]
\centering
\includegraphics[width=\textwidth]{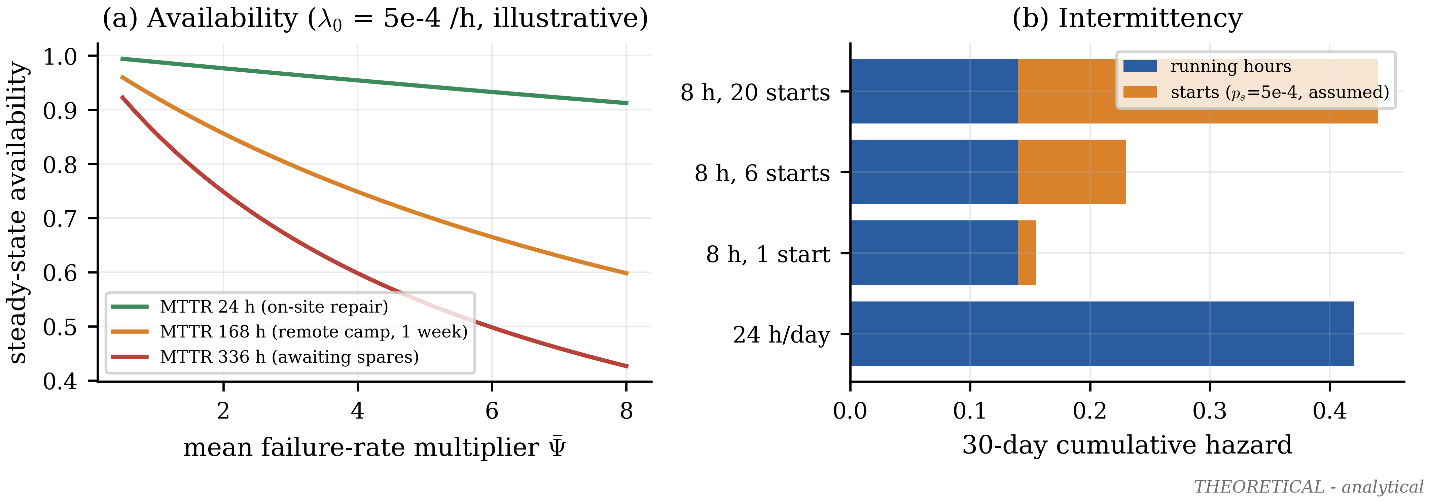}
\caption{(a) Steady-state availability against mean-rate-of-failure multiplier for three mean time to restore (b) Contribution of running hours and start--stop cycles to the 30-day cumulative hazard (illustrative $p_{s}$).}
\label{fig:12}
\end{figure*}

\subsection{Model comparison on held-out pumps (simulation)}
\label{sec:6.5}

Table~\ref{tab:7} and Fig.~\ref{fig:11} summarise the comparison. When the power law was the true model (S1), the proposed model gave the lowest held-out negative log-likelihood (1.955 per failure; best in 45\% of replicates), followed closely by Weibull PH and Eq.~\eqref{eq:9}, and all covariate models clearly outperformed the classical exponential model fitted to the same data (2.051). Cox, Weibull PH and the proposed model returned nearly identical exponent estimates, as Section~\ref{sec:4.1} anticipates. When failures followed Weibull wear-out (S2), Weibull PH was best in every replicate (1.078 against 1.376). When the true flow effect was double-sided (S3), Eq.~\eqref{eq:9} was best (1.243 against 1.252), though only narrowly, because solar pumps in D-mon used a little period which was far above the BEP. The concordance was the same for all covariate models (0.61 to 0.65). When the assumptions of the monotone and constant baseline hold, the power-law is therefore preferred. Cox regression provides the safer initial analysis of the field data, which frees the baseline. In at least one comparison which focused on the choice of a variable, a Weibull regression surpassed the Cox model in predictive performance~\cite{alharbi2024}.

\subsection{Pump-curve-consistent scenarios}
\label{sec:6.6}

Table~\ref{tab:3} lists the operating points of Figure~\ref{fig:2}. On grid supply, every fall in the water level moves the pump to partial load. The monotone law then predicts lower risk ($\Psi = 0.97$ and 0.89 for falls of 10 m and 20 m), whereas the two-sided form predicts higher risk (1.17 and 1.77). On solar supply, a reduction in speed to 0.85 lowers head and flow together, and the monotone law gives 0.67. Integrated with the median seasonal drawdown of 3.4 m (S6), the flow decreased to 5.7 m\textsuperscript{3}/h, below the motor-cooling flow; the double-sided form then gives 1.10, while the monotone's law still predicted lower risk (0.65). Under the double-sided form the physically reachable hydraulic states shift the rate of failure by less than a factor of two, and large multipliers arise only from the illustrative TDS term.

\subsection{Illustration of Intermittency and availability}
\label{sec:6.7}

The diurnal profile, running for 8 h rather than 24 h a day, reduces the 30-day running hazard by two thirds. If each start carries a failure probability of $5\times10^{-4}$, starts contribute 10\% of the hazard at one start per day and 68\% at twenty starts per day (Fig.~\ref{fig:12}b). For the nominal and severe failure rates, the steady-state availability with a one-week mean time to restore is 0.92 and 0.60; with a two-week wait for spares, it falls to 0.86 and 0.43 (Fig.~\ref{fig:12}a). A renewal simulation with time-varying $\Psi$ agreed with Eq.~\eqref{eq:13} to within 1.5 \% points; the tiny difference emanates due to the MTTF, which is not exactly $\frac{1}{(\overline{\Psi}\ \lambda_{0})}$, where $\Psi$ varies within a cycle. These values give an illustration of the manner of the structure behaviour; they are not estimates for any practical pump.

\section{Discussion}
\label{sec:7}

\subsection{Contribution of the formulation}
\label{sec:7.1}

The analysis supports a narrower claim in this instance. A multiplicative power law of operating variables is a proportional-hazards model, and as such it is not new~\cite{cox1972,kumar1994,nelson2009}. Three elements are, however, specific to small borehole pumps and, therefore, defensible. First, head and flow should be generated from the pump and system curves (Eq.~\eqref{eq:8}); this eliminates arbitrary scenarios and explains why the head and flow exponents are confounded at a fixed speed. Second, the flow effect must be double-sided about the BEP (Eq.~\ref{eq:9})~\cite{gulich2020,hydraulicinstitute2017}. Third Eq.~\eqref{eq:11} shows that the exponents are bounded by mechanism shares, which connects them to failure-mode records that utilities can collect. The model hence implies how failure risk response to the operating state; it does not show how a practical pump responds, and only failure records can do that.

\subsection{Data requirements for decentralised operators}
\label{sec:7.2}

The outcome of identifiability translate directly into data requirements. A single small system will rarely accumulate the adequate number of failures to estimate the head and flow exponents separately, so records from numerous pumps are required. The minimum record is a failure log with the pump identifier; the dates of installation, failure and repair; the failure mode; run hours or a proxy for run time; the number of starts; and periodic head, flow, speed and, where possible, water chemistry. A template is distributed with the code. Low-cost sensor networks can provide some of these variables, although calibration drift and robustness of the environment constraint them in the field~\cite{michalke2026}. The NGA water records data can be analysed for obtaining the static-head driver. Provided with the uncertainty of the field-estimated rates (Fig.~\ref{fig:10}a), the best initial step is the Cox model with pump-curve-consistent covariates, carrying on to a parametric form e.g. Eq.~\eqref{eq:9} only if the data support a constant or Weibull baseline. The sequence agrees with practice in condition-based maintenance~\cite{vlok2002,jardine2006} and with the survival analysis of the hand pump by~\cite{foster2018}. Complementary pathways can be provided by different approaches from various works for instance~\cite{butukuri2025}'s work was on statistical and condition-monitoring methods to the remaining life of pump motors, other authors~\cite{zivkovic2025} conducted their research on mission-profile stress testing of motor drives, and resilience-based research on pump operation~\cite{zhuang2013}.

\subsection{Limitations}
\label{sec:7.3}

The main limitation is the lack of pump failure records, which leads to the fact that all model comparisons are based on simulated failures. The system and pump curves are representative rather than observed, and the operator-state simulator assumes continuous operation within every month. Other assumptions made were on datum and measurement protocol due to the absence of water-level data which did not have a data dictionary. In practice the proportional-hazards goodness-of-fit tests assumptions have low power~\cite{grant2014}, so that the selection between PH and AFT forms will stay uncertain even when the field data become present. Intermittency was represented only through running hours and a start term with an unknown per-start probability, and dry running, electrical transients, aging and maintenance quality were not modelled. The availability results depend on assumed restoration times. Finally, the literature summary in Section~\ref{sec:2} is not a systematic review.

\section{Conclusions}
\label{sec:8}

The operationally conditioned exponential model of the current work is an exponential proportional-hazards model with log-transformed covariates, and therefore a special case of the Cox, Weibull-PH and inverse-power-law models. For small borehole pumps, a defensible formulation generates head and flow using pump and system curves, treats the flow through a two-sided term about the best-efficiency point and bounds the exponents by bearing-life and erosive-wear relations. The TDS has no physical basis and hence it could only be estimated. Once the operating state varies with time the survival function is no longer exponential, and over a fixed horizon it coincides with a classical model having a re-rated constant.

The available NGA records (41,715 groundwater levels and 116 pumping tests) contain no failure data. With the quantities they can describe, the TDS exponent is not identifiable and the head and flow exponents are strongly confounded. For variable speed pumps that are monitored, the number of failures required have a range of 121 to 145, for the TDS and flow exponents and roughly 1,147 for the head exponent. In simulation, the proposed model predicted held-out failures best only when its assumptions were true. The reported 5.8\% 30-day effect emanates wholly from the assumed TDS transient and baseline rate. Its value is smaller than the uncertainty of the field failure rate estimated from approximately fewer than 160 failures. The contribution of this work is therefore a physically admissible and testable model structure, a quantified statement of its data requirements and an open calibration pipeline. Calibration and validation on pooled field failure records are the necessary next step.

\section*{CRediT authorship contribution statement}

\textbf{Blessed Ziyambe:} Conceptualization, Methodology, Software, Formal analysis, Data curation, Writing -- original draft, Visualization. \textbf{Nnamdi I. Nwulu:} Supervision, Writing -- review \& editing. \textbf{Seun O. Olukanmi:} Supervision, Writing -- review \& editing.

\section*{Declaration of competing interest}

The authors declare that they have no known competing financial interests or personal relationships that could have appeared to influence the work reported in this paper.

\section*{Funding}

The work did not receive any funding.

\section*{Data availability}

The groundwater-level and pumping test-data were obtained from the National Groundwater Archive (NGA) of the Department of Water and Sanitation (DWS), South Africa as two exports (\nolinkurl{3220swl_wdp_20261113_104441_DataExport_1.csv}, SHA-256 beginning \nolinkurl{f7cdfac60753db5a}; \nolinkurl{3220pumpt_wdp_20261113_104550_DataExport_1.csv}, SHA-256 beginning \nolinkurl{8d08c27d40db874f}), dated 13 November 2026, and are not available for redistribution by the authors. Readers can get them by making a request to the stated organization. No pump failure records were used.

\section*{Code availability}

The analysis notebook (version 4.0.0), with its README, CITATION file, MIT licence, frozen package versions, run manifest and failure-record template, is available from the corresponding author and will be deposited in a public repository with a DOI before publication.

\section*{Declaration of generative AI and AI-assisted technologies}

The authors used QuillBot for language editing. The authors reviewed and edited the output and take full responsibility for the content.

\bibliographystyle{IEEEtran}
{\small\bibliography{references}}

\end{document}